\pdfoutput=1
\documentclass{article}
\usepackage[utf8]{inputenc}
\usepackage{verbatim}
\usepackage{hepnames}
\usepackage{amsmath}
\usepackage{amsthm}
\usepackage{graphicx}
\makeatletter

\providecommand{\tabularnewline}{\\}

\theoremstyle{plain}
\newtheorem{thm}{\protect\theoremname}
\theoremstyle{definition}
\newtheorem{example}[thm]{\protect\examplename}
\theoremstyle{definition}
\newtheorem{defn}[thm]{\protect\definitionname}
\theoremstyle{remark}
\newtheorem{rem}[thm]{\protect\remarkname}
\theoremstyle{plain}
\newtheorem{prop}[thm]{\protect\propositionname}
\theoremstyle{plain}
\newtheorem{lem}[thm]{\protect\lemmaname}

\usepackage{kr}

\usepackage{times}
\usepackage{soul}
\usepackage{url}
\usepackage[small]{caption}
\usepackage{graphicx}
\usepackage{amsthm}
\usepackage{algorithm}
\usepackage{algorithmic}
\usepackage{latexsym}
\usepackage{booktabs}
\usepackage{enumitem}
\usepackage{color}

\usepackage{verbatim}
\usepackage{amsmath}
\usepackage{amssymb}

\usepackage{tikz}

\usepackage[bookmarks=false,
 breaklinks=false,pdfborder={0 0 1},backref=section,colorlinks=false]
 {hyperref}
\hypersetup{
 hidelinks}

\title{Tractable Fragments of Topological Temporal Sequences of  Constant-Size Moving Regions}

\author{%
    Quentin Cohen-Solal
    \affiliations
    LAMSADE, Université Paris Dauphine--PSL, CNRS, Paris, France
    \emails
    quentin.cohen-solal@dauphine.psl.eu
}
\hypersetup{
  pdfauthor={Quentin Cohen-Solal},
  pdftitle={Tractable Fragments of Topological Temporal Sequences of Constant-Size Moving Regions}
}

\makeatother

\providecommand{\definitionname}{Definition}
\providecommand{\examplename}{Example}
\providecommand{\lemmaname}{Lemma}
\providecommand{\propositionname}{Proposition}
\providecommand{\remarkname}{Remark}
\providecommand{\theoremname}{Theorem}

\begin{document}
\maketitle
\begin{abstract}
In this paper, we focus on qualitative temporal sequences of topological
information about constant-size moving regions and on the multi-algebra
framework from which it is defined. We start by identifying properties
to simplify the application of tractability theorems of the multi-algebra
framework. We then consider the context of topological temporal sequences
describing the evolution of constant-size regions at consecutive time
points. We show that unlike the context of variable-size regions,
there are (large) algebraically tractable fragments containing all
basic relations. 
\end{abstract}
\global\long\def\R{\mathfrak{R}}%
\global\long\def\NP{\mathrm{NP}}%
\global\long\def\hier{\mathfrak{h}}%
\global\long\def\E{\mathtt{E}}%
\global\long\def\S{\mathcal{S}}%
\global\long\def\ca{\mathfrak{C}}%
\global\long\def\U{\mathcal{U}}%
\global\long\def\T{\mathcal{T}}%
\global\long\def\TS{\mathfrak{T}}%
\global\long\def\P{\mathcal{P}}%
\global\long\def\Nrcc{\mathcal{N}}%
\global\long\def\NPrcc{\mathcal{NP}_{8}}%
\global\long\def\Prcc{\mathcal{P}_{8}}%
\global\long\def\A{\mathcal{A}}%
\global\long\def\F{\mathcal{F}}%
\global\long\def\B{\mathcal{B}}%
\global\long\def\Base{\boldsymbol{\mathcal{B}}}%
\global\long\def\cbase{\widehat{\Base}}%
\global\long\def\a#1{\mathrm{a}_{#1}}%
\global\long\def\PA{\mathrm{PA}}%
\global\long\def\IA{\mathrm{IA}}%
\global\long\def\HH{\mathcal{H}_{8}}%
\global\long\def\CH{\mathcal{C}_{8}}%
\global\long\def\QH{\mathcal{Q}_{8}}%
\global\long\def\ERA{\mathrm{ERA}}%
\global\long\def\RCCH{\mathrm{RCC}_{8}}%
\global\long\def\RCCAH{\mathrm{RCA}_{8}}%
\global\long\def\TRCCHt{\mathrm{T\RCCH^{s}}}%
\global\long\def\TRCCHsv{\mathrm{T\RCCH^{s,n}}}%
\global\long\def\TRCCHsd{\mathrm{T\RCCH^{s,d}}}%
\global\long\def\RCCHc{\mathcal{C}_{\RCCH}}%
\global\long\def\RCCHmax{\mathcal{S}_{\RCCH}}%
\global\long\def\ERAc{\mathcal{C}_{\ERA}}%
\global\long\def\ERAmax{\mathcal{S}_{\ERA}}%
\global\long\def\PAc{\mathcal{C}_{\PA}}%
\global\long\def\PAmax{\mathcal{S}_{\PA}}%
\global\long\def\IAc{\mathcal{C}_{\IA}}%
\global\long\def\IAmax{\mathcal{S}_{\IA}}%
\global\long\def\pp{{\scriptstyle \bigtriangleup}}%
\global\long\def\ppi{{\scriptstyle \bigtriangledown}}%
\global\long\def\tp{\overset{{\scriptstyle \bigtriangleup}}{{\scriptstyle \bigtriangledown}}}%
\global\long\def\rb{b}%
\global\long\def\rpb{\cdot b}%
\global\long\def\rbp{b\cdot}%
\global\long\def\rpbp{<}%
\global\long\def\rs{s}%
\global\long\def\rps{\cdot s}%
\global\long\def\rf{f}%
\global\long\def\rpf{\cdot f}%
\global\long\def\ro{o}%
\global\long\def\rm{m}%
\global\long\def\rd{d}%
\global\long\def\rpd{\cdot d}%
\global\long\def\re{e}%
\global\long\def\rpe{=}%
\global\long\def\rdi{\bar{d}}%
\global\long\def\rpdi{\cdot\bar{d}}%
\global\long\def\roi{\bar{o}}%
\global\long\def\rmi{\bar{m}}%
\global\long\def\rsi{\bar{s}}%
\global\long\def\rpsi{\cdot\bar{s}}%
\global\long\def\rfi{\bar{f}}%
\global\long\def\rpfi{\cdot\bar{f}}%
\global\long\def\rbi{\bar{b}}%
\global\long\def\rpbi{\cdot\bar{b}}%
\global\long\def\rbip{\bar{b}\cdot}%
\global\long\def\rpbip{>}%
\global\long\def\conv{\mathop{\Rsh}}%
\global\long\def\upconv{\mathop{\uparrow}}%
\global\long\def\downconv{\mathop{\downarrow}}%
\global\long\def\convde#1{{_{#1}\Rsh}}%
\global\long\def\c{\mathrm{C}}%
\global\long\def\dr{\mathrm{DR}}%
\global\long\def\pp{\mathrm{PP}}%
\global\long\def\o{\mathrm{O}}%
\global\long\def\p{\mathrm{P}}%
\global\long\def\dc{\mathrm{DC}}%
\global\long\def\ec{\mathrm{EC}}%
\global\long\def\po{\mathrm{PO}}%
\global\long\def\tpp{\mathrm{TPP}}%
\global\long\def\ntpp{\mathrm{NTPP}}%
\global\long\def\tppi{\mathrm{\overline{TPP}}}%
\global\long\def\ppi{\mathrm{\overline{PP}}}%
\global\long\def\ntppi{\mathrm{\overline{NTPP}}}%
\global\long\def\eq{\mathrm{EQ}}%
\global\long\def\convinv{\{\Rsh^{-1}\}}%
\global\long\def\inv#1{\overline{#1}}%
\global\long\def\contrainte#1#2#3{#1\mathrel{#2}#3}%
\global\long\def\and{\thinspace\wedge\thinspace}%
\global\long\def\ou{\thinspace\vee\thinspace}%
\global\long\def\liste#1#2{\left\{  #1\,|\,#2\right\}  }%
\global\long\def\TRCCHvcp{\mathrm{T\RCCH^{n}}[\eq\nleftrightarrow\ntpp]}%
\global\long\def\TRCCHdcp{\mathrm{T\RCCH^{d}}[\eq\nleftarrow\ntpp]}%
\global\long\def\Sntpp{\S^{{\scriptscriptstyle \ntpp\Rightarrow\tpp}}}%
\global\long\def\Sntpppo{\S^{{\scriptscriptstyle \ntpp\Rightarrow\po}}}%
\global\long\def\Qntpp{\mathcal{Q}_{8}^{{\scriptscriptstyle \ntpp\Rightarrow\tpp}}}%
\global\long\def\Qntpppo{\mathcal{Q}_{8}^{{\scriptscriptstyle \ntpp\Rightarrow\po}}}%
\global\long\def\Hntpp{\HH^{{\scriptscriptstyle \ntpp\Rightarrow\tpp}}}%
\global\long\def\Hntpppo{\HH^{{\scriptscriptstyle \ntpp\Rightarrow\po}}}%
\global\long\def\vois{\mathop{\updownarrow}}%
\global\long\def\implique{\,\implies\,}%
\global\long\def\cquatre#1#2#3#4{(#1,#2,#3,#4)}%
\global\long\def\cdeux#1#2{\left(#1,#2,\right)}%
\global\long\def\ctrois#1#2#3{\left(#1,#2,#3\right)}%
\global\long\def\liste#1#2{\left\{  #1\,|\,#2\right\}  }%
\global\long\def\icclo{\mathord{\scomp\sinter}\text{-closed}}%
\global\long\def\STC{\mathrm{STC}}%
\global\long\def\STA{\mathrm{STA}}%
\global\long\def\cconv{\mathop{\Rsh}}%
\global\long\def\PAs{\mathcal{S}_{\PA}}%
\global\long\def\RCAH{\mathrm{\RCA_{8}}}%
\global\long\def\RCAHs{\mathcal{S}_{\RCAH}}%
\global\long\def\RCAHc{\mathcal{C}_{\RCAH}}%
\global\long\def\RCA{\mathrm{RCA}}%
\global\long\def\atome{\in}%
\global\long\def\Cl#1{\mathfrak{C}\left(#1\right)}%
\global\long\def\sep{\quad}%
\global\long\def\minisep{\ }%
\global\long\def\et{\,\wedge\,}%
\global\long\def\ou{\,\vee\,}%
\global\long\def\Aa{\mathcal{A}}%
\global\long\def\id{\mathrm{id}}%
\global\long\def\comp{\circ}%
\global\long\def\vide{\varnothing}%
\global\long\def\sinter{\cap}%
\global\long\def\sinter{\cap}%
\global\long\def\svide{\varnothing}%
\global\long\def\sinv#1{\overline{#1}}%
\global\long\def\sbigunion{\bigcup}%
\global\long\def\sunion{\cup}%
\global\long\def\acompl#1{#1^{c}}%
\global\long\def\scomp{\comp}%
\global\long\def\avide{\vide}%
\global\long\def\ainter{\cap}%
\global\long\def\aunion{\cup}%
\global\long\def\aeq{\mathrm{e}}%
\global\long\def\Ba{\B}%
\global\long\def\acomp{\scomp}%
\global\long\def\ainv#1{\inv{#1}}%
\global\long\def\I{\varphi}%
\global\long\def\indexes{\left\{  1,\ldots,m\right\}  }%

\section{Introduction}

Reasoning about time and space is predominant in our everyday life.
Computers can carry out them using quantitative approaches. Unfortunately,
with human-computer interaction, quantitative data is often unnecessary
or even unavailable. Thus, research focused on \emph{qualitative}
approaches for temporal and spatial reasoning, in the areas of artificial
intelligence, geographical information systems, databases, and multimedia
\cite{chittaro2000temporal,chen2015survey}.

Qualitative reasoning allows analysing of qualitative descriptions
of the world. These descriptions are logical formulas and in particular
mostly \emph{constraint networks,} that is to say systems of relations
of the form $\contrainte x{R_{xy}}y$, $\contrainte y{R_{yz}}z$,
$\contrainte x{R_{xz}}z$, ... where $R_{xy},R_{yz}$, $R_{xz}$,
... are relations belonging to a specific set of relations and $x,y,z$,
... are some variables belonging to a specific set of entities (generally
numbers or geometric entities). One of the main reasoning problems
is to decide if a description is \emph{satisfiable}, i.e. if there
exists a solution which satisfies each constraint of the constraint
network (i.e. which satisfies each relation of the system). 
\begin{example}
An example of constraint networks on three set variables $x,y,z$
is: ``$\contrainte x{\subseteq}y$, $\contrainte y{\subseteq}z$,
$\contrainte x{\mathrm{\dc}}z$'' where the relation $\dc=\liste{\left(x,y\right)}{x\cap y=\vide}$.
This description is not satisfiable since there are no sets $x,y,z$
satisfying these constraints. 
\end{example}

Research about qualitative formalisms focuses mainly on four axes:
formalizing languages (generally by defining a particular set of relations
and its associated reasoning operators), determining algorithms deciding
the satisfiability of the associated descriptions, studying the algorithmic
complexity of the satisfiability problems, and determining tractable
fragments (that is to say determining, in particular, subsets of relations
having a polynomial complexity).

Several problems, that are found in the context of planning, simulation,
robotics, intelligent environments and human-computer interaction~\cite{landsiedel2017review,cohn1998exploiting,westphal2011guiding,mansouri2016robot,sioutis2017towards},
require the reasoning on temporal \emph{and} spatial qualitative information
to be solved. Thus, many \emph{spatio-temporal formalisms} have been
studied~\cite{westphal2013transition,sioutis2014qualitative,sioutis2015ordering,sioutis2015generalized,cohen2017temporal,ligozat2013qualitative,chen2015survey,dylla2017survey}. 
\begin{example}
An example of spatio-temporal description on three sets at two distinct
instants $t_{1}$ and $t_{2}$ is: at $t_{1}$ $\contrainte x{\subseteq}y$,
$\contrainte y{\subseteq}z$, and $\contrainte x{\subseteq}z$ ; at
$t_{2}$ $\contrainte x{\supsetneq}y$, $\contrainte y{\supsetneq}z$,
and $\contrainte x{\supsetneq}z$. This description is satisfiable
except if we require that the sets have a constant size. 
\end{example}

Most spatio-temporal formalisms decompose into a spatial formalism
and a temporal formalism. One of the simplest formalisms is the point
algebra. It describes the relative positions of points on a line (a
line in space or the timeline for example). Another classic formalism,
more expressive than the point algebra, is $\RCCH$. It describes
the \emph{topological relations} between regions, i.e. based on inclusion
and contact.

The \emph{qualitative temporal sequences} \cite{westphal2013transition,cohen2017temporal}
are one of the simplest spatio-temporal formalisms, in the sense that
there is no uncertainty about temporal information. Strong negative
complexity results have been identified for one of the simplest spatial
formalisms: deciding the satisfiability of a temporal sequence over
the point algebra is $\NP$-complete (even while restricting the language
to \emph{basic relations} and \emph{the universal relation})~\cite{westphal2013transition}.
Although $\RCCH$ is more expressive than the point algebra, there
could be fragments of $\RCCH$, not expressible in the context of
the point algebra, which could therefore be tractable. However, no
tractable fragment containing all the basic relations has been identified
for the moment. In fact, there are no fragment containing all the
basic relations, which is \emph{algebraically} tractable (alge. tractable)
, i.e. there does not exist a fragment for which the classical procedure
to decide the satisfiability in polynomial time, the \emph{algebraic
closure}, decides the satisfiability~\cite{cohen2020tractable}.
Nevertheless, by changing the classical semantics of temporal sequences,
by considering that the sequences describe the evolution of regions
on a partition of time (i.e. a contiguous sequence of points and intervals)
instead of the evolution of regions on a sequence of time points,
(large) tractable fragments have been identified~\cite{cohen2020tractable}.
One can then wonder whether it would be possible to obtain tractable
fragments with the classical semantics of temporal sequences, at least
by imposing particular constraints on regions, such as imposing size
preservation. In addition to being able to potentially change the
complexity, the study of constant-size regions is important for some
practical applications.

We therefore study in this paper the complexity of deciding the satisfiability
of topological temporal sequences of constant-size regions. We identify
(large) algebraically tractable fragments, containing all the basic
relations, in the context of the classic temporal sequence semantics,
where regions are described on time points.

We also make several contributions to the formal framework of multi-algebras,
on which the previous results are based: we identify properties to
simplify the application of the two multi-algebras tractability theorems.

In the next section, we present related work: the $\RCCH$ formalism,
temporal sequences over $\RCCH$, and the multi-algebra framework
including its two tractability theorems. In Section~\ref{sec:Simplification-and-Generalizatio-1},
we identify properties to simplify the application of tractability
theorems. In Section~\ref{sec:-temporaliser-sans-relations-1}, we
introduce our result about the semantics of classical temporal sequences.

\section{Background}

\subsection{Related Work}

There are a lot of works about spatio-temporal reasoning and its complexity.
Tractable fragments have been found in the context of topological
temporal sequences describing the evolution of \emph{constant-size}
regions at non-\emph{neighboring} instants (i.e. with no constraint
about relations of regions between the instants)~\cite{cohen2017temporal}.
The temporal sequences that we consider describe regions at neighboring
instants. In this context, there are more interdependencies and this
changes the complexity. For example, temporal sequences of neighboring
instants with the point algebra is $\NP$-complete whereas without
neighboring instants, it is polynomial. An analogous problem is \emph{temporal
sequence ordering} (at neighboring instants). It is also $\NP$-complete
for several fundamental formalisms, such as $\RCCH$~\cite{sioutis2015ordering}.
More temporally expressive formalisms have been proposed too. For
example, $\RCCH$ augmented with the temporal expressivity of \emph{Allen's
interval algebra} has been studied~\cite{gerevini2002qualitative}.
The cardinal direction calculus has also been augmented with the Allen's
interval algebra~\cite{ragni2006temporalizing}.

In general, a qualitative spatio-temporal formalism is based on a
transition graph, i.e. a graph representing the possible evolutions
of basic relations. Two types of graphs have been studied: \emph{neighbourhood
graph}s~\cite{freksa1991conceptual} and \emph{dominance graph}s~\cite{galton2001dominance,galton2000qualitative}.
In a neighbourhood graph, two relations $b$, $b'$ are \emph{neighbour}
(i.e. adjacent in the graph), if there exists a pair of evolving entities
$(e,e')$ satisfying $b$ at an instant $t$ and $b'$ at an instant
$t'$, and satisfying $b$ or $b'$ between $t$ and $t'$. In a dominance
graph, a relation $b$ dominates another relation $b'$ (i.e. there
is an arc from $b'$ to $b$ in the graph), denoted by $b\vdash b'$,
if there exists $t,t'\in\mathbb{R}$ and a pair of evolving entities
$(e,e')$ satisfying $b$ at $t$ and satisfying $b'$ at each instant
of $]t,t']$. Many transition graphs have been determined (see Related
Work of~\cite{cohen2020tractable} for references).

Qualitative spatio-temporal reasoning is also a research subject in
the context of logics (see Related Work of~\cite{cohen2020tractable}
for references). With the qualitative spatio-temporal logics, deciding
the satisfiability is generally PSPACE-hard. Moreover, time ontologies
based on points and/or intervals have been studied~\cite{van2013logic}.
The Event Calculus, a logic of action and change, is a particular
example in which properties can be expressed at instant and interval
\cite{kowalski1989logic}.

Note that \cite{sioutis2021qualitative} conducts a survey about qualitative
reasoning.

\subsection{Region Connection Calculus $\protect\RCCH$}

$\RCCH$ \cite{randell1992spatial,li2003region,ligozat2013qualitative}
is one of the fundamental qualitative formalisms. As any classic qualitative
formalism~\cite{ligozat2013qualitative,chen2015survey,dylla2017survey},
it is a triplet $\left(\A,\U,\varphi\right)$ with $\A$ a relations
set forming a finite \emph{non-associative binary relation algebra},
$\U$ the \emph{universe}, i.e. the set of entities that we consider,
and $\varphi$ a specific interpretation function associating with
each relation of $\A$ a relation over $\U$.
\begin{thm}
\cite{maddux1982some,hirsch2002relation}\label{def:algebre-non-associative}
A non-associative relation algebra is a tuple $(\Aa,\aunion,\acompl{},\avide,\Ba,\acomp,\ainv{\cdot},\aeq)$
such that $(\Aa,\aunion,\acompl{},\avide,\Ba)$ is a boolean algebra
and that the following properties are satisfied for all $x,y,z\in\Aa$,
with $x\ainter y=\acompl{(\acompl x\aunion\acompl y)}$ : 
\begin{align*}
\begin{aligned}\ainv{\ainv x} & =x\\
\ainv{(x\aunion y)} & =\ainv x\aunion\ainv y\\
\ainv{(x\acomp y)} & =\ainv y\acomp\ainv x
\end{aligned}
 &  & \begin{gathered}\aeq\acomp x=x\acomp\aeq=x\\
x\acomp(y\aunion z)=x\acomp y\aunion x\acomp z\\
(x\acomp y)\ainter\ainv z=\avide\iff(y\acomp z)\ainter\ainv x=\avide
\end{gathered}
\end{align*}

A non-associative relation algebra is \emph{finite} if $\A$ is finite.
\end{thm}

\begin{figure}[t]
\begin{centering}
\includegraphics[width=\columnwidth]{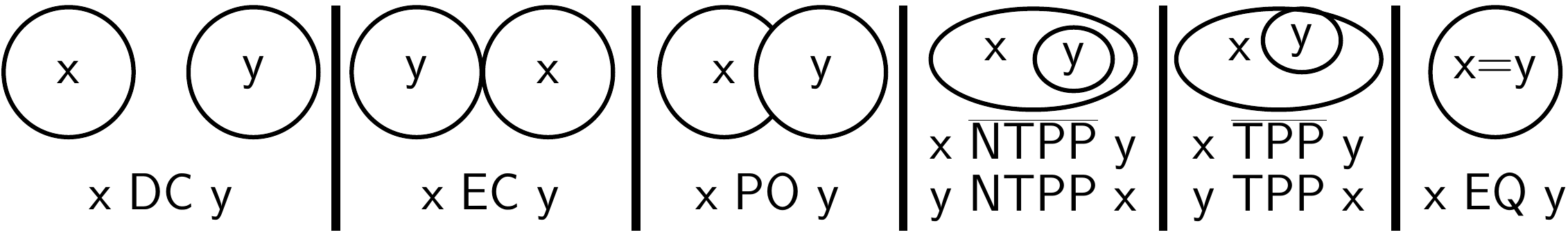}
\par\end{centering}
\centering{}\caption{The $8$ basic relations of $\protect\RCCH$ in the plane.}
\label{fig:RCC8_relations_horizontal}
\end{figure}

\begin{figure}
\begin{centering}
\includegraphics[width=0.8\columnwidth]{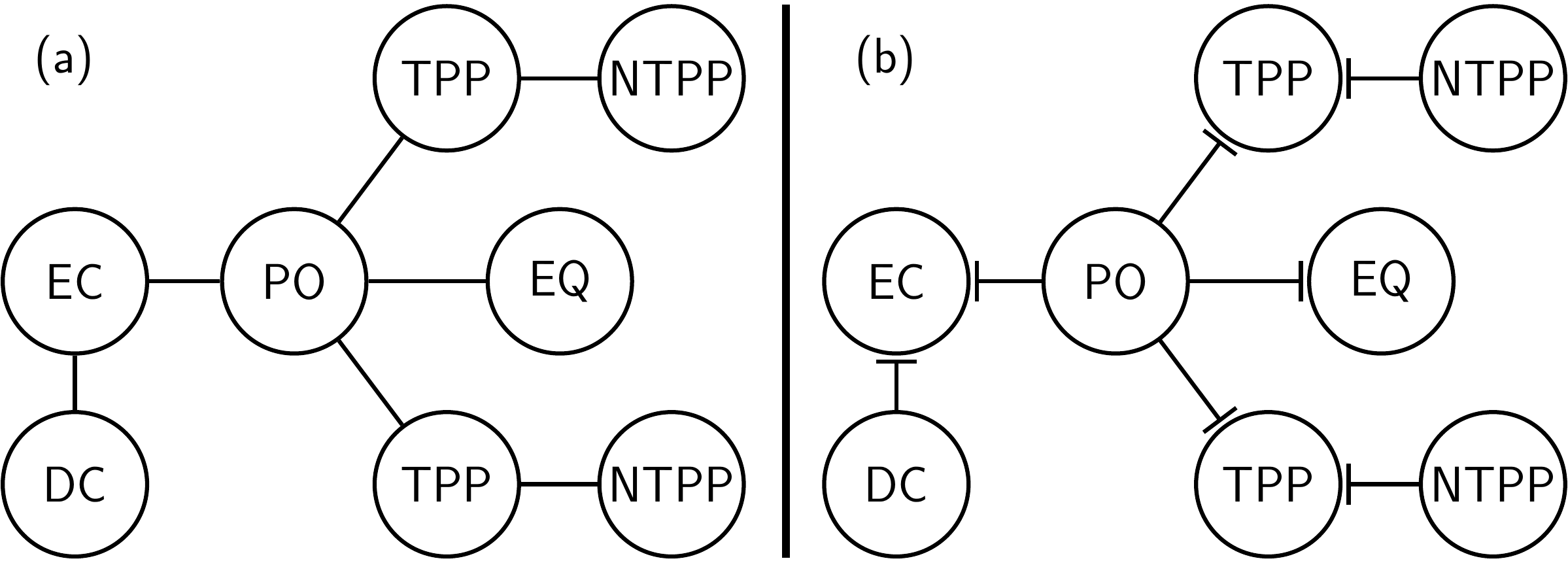}
\par\end{centering}
\caption{Neighbourhood graph of $\protect\RCCH$ (a) and dominance graph of
$\protect\RCCH$ (b) with constant-size regions.}\label{fig:Graphe-de-voisinage}
\end{figure}

The algebra $\A$ of $\RCCH$ is denoted by $\RCCAH$. The universe
$\U$ of $\RCCH$ is the set of regions of a certain topological space
$\TS$, generally $\mathbb{R}^{n}$. Thus, the regions are the non-empty,
\emph{closed} and \emph{regular} subsets of $\TS$. Every relation
of any algebra $\A$ is decomposable as a unique union of special
relations of $\A$. This special relations are called \emph{basic}.
The $8$ basic relations of $\RCCH$ are: $\dc$ (disconnected), $\ec$
(externally connected), $\po$ (partially overlapping), $\eq$ (equal),
$\tpp$ (tangential proper part), $\ntpp$ (non-tangential proper
part), and the converse of the two previous relations are illustrated
in Figure~\ref{fig:RCC8_relations_horizontal} and defined in Table~\ref{tab:def-relations-rcc8}.
Thus, any $\RCCH$ relation is a union of some of these basic relations.
The set of $\RCCH$ basic relations is denoted by $\Base_{\RCCH}$.
The \emph{universal relation} (i.e. the union of all relations) is
denoted by $\B_{\RCCH}$. The empty relation is denoted by $\vide$.
The relation operator of the algebra $\A$ are: the \emph{union} $\cup$,
the \emph{intersection} $\cap$, the \emph{converse} $\inv{\cdot}$,
and the \emph{(abstract) composition} $\comp$. These operators are
the base of reasoning procedures by allowing to infer new relations:
$\contrainte xry\implies\contrainte y{\inv r}x$, $\contrainte xry\and\contrainte x{r'}y\implies\contrainte x{\left(r\cap r'\right)}y$,
and $\contrainte xry\and\contrainte y{r'}z\implies\contrainte x{\left(r\comp r'\right)}z$
(with $r,r'\in\A$ and $x,y,z$ being entity variables). The abstract
composition $\comp$ of $\RCCH$ is the \emph{weak composition}: $r\comp r'=\bigcup\liste{b\in\Base_{\RCCH}}{\varphi\left(b\right)\cap\left(\varphi\left(r\right)\comp\varphi\left(r'\right)\right)\neq\vide}$
with $r,r'\in\A$. For example, the composition of relations $\ntpp\cup\eq$
and $\ntpp$ is the relation $\ntpp$. The composition of basic relations
is described in a so-called \emph{composition table}~\cite{li2003region}.
The classical neighbourhood (resp. dominance) graph of $\RCCH$ with
constant-size regions is described in Figure~\ref{fig:Graphe-de-voisinage}.a
(resp. in Figure~\ref{fig:Graphe-de-voisinage}.b).

\begin{table}
\begin{centering}
\begin{tabular}{|c|c|}
\hline 
Relation & Definition\tabularnewline
\hline 
\hline 
$\contrainte x{\dc}y$ & $\lnot\left(\contrainte x{\c}y\right)$\tabularnewline
\hline 
$\contrainte x{\p}y$ & $\forall z\quad\contrainte z{\c}x\implies\contrainte z{\c}y$\tabularnewline
\hline 
$\contrainte x{\pp}y$ & $\contrainte x{\p}y\and\lnot\left(\contrainte y{\p}x\right)$\tabularnewline
\hline 
$\contrainte x{\eq}y$ & $\contrainte x{\p}y\and\contrainte y{\p}x$\tabularnewline
\hline 
$\contrainte x{\o}y$ & $\exists z\quad\contrainte z{\p}x\and\contrainte z{\p}y$\tabularnewline
\hline 
$\contrainte x{\po}y$ & $\contrainte x{\o}y\and\lnot\left(\contrainte x{\p}y\right)\and\lnot\left(\contrainte y{\p}x\right)$\tabularnewline
\hline 
$\contrainte x{\ec}y$ & $\contrainte x{\c}{y\and\lnot\left(\contrainte x{\o}y\right)}$\tabularnewline
\hline 
$\contrainte x{\tpp}y$ & $\contrainte x{\pp}{y\and\left(\exists z\ \contrainte z{\ec}x\and\contrainte z{\ec}y\right)}$\tabularnewline
\hline 
$\contrainte x{\ntpp}y$ & $\contrainte x{\pp}{y\and\lnot\left(\exists z\ \contrainte z{\ec}x\and\contrainte z{\ec}y\right)}$\tabularnewline
\hline 
$\contrainte x{\tppi}y$ & $\contrainte y{\tpp}x$\tabularnewline
\hline 
$\contrainte x{\ntppi}y$ & $\contrainte y{\ntpp}x$\tabularnewline
\hline 
\end{tabular}
\par\end{centering}
\caption{Definitions of RCC relations from the \emph{contact relation} $C(x,y)$
which means that the closed regions $x$ and $y$ intersect ($P$
is the \emph{part} \emph{relation} and $\protect\o$ the \emph{overlap
relation} ; variables $x,y,z$ are closed regions).}\label{tab:def-relations-rcc8}
\end{table}

Descriptions based on $\RCCH$ are generally formalised as qualitative
constraint networks. A qualitative constraint network is a conjunction
of relations between different entity variables. For instance, the
$\RCCH$ description $\contrainte x{\dc\cup\ec}y\and\contrainte z{\tpp\cup\ntpp\cup\eq}y$
means that the interiors of regions $x$ and $y$ are disjoint and
that the region $z$ is included in $y$. For qualitative constraint
networks whose relations belong to $\RCCAH$, the satisfiability decision
is $\NP$-complete~\cite{renz1999maximal}. However, tractable fragments
have been identified, which consist of restricting the constraint
network relations to a particular subset of $\RCCAH$. Large tractable
subsets, maximal for tractability and containing all the basic relations
and the universal relation have been identified~\cite{renz1999maximal}.
These subsets are denoted $\HH$, $\QH$, and $\CH$ and are defined
in Table~\ref{tab:Definitions-de-Q8,H8,C8}. It is important to note
that applying the \emph{algebraic closure}, which is a polynomial
reasoning operator on networks (based on the algebra operators), decides
satisfiability for these subsets.

\begin{table*}
\begin{centering}
\begin{tabular}{|c|c|}
\hline 
 & Definition\tabularnewline
\hline 
\hline 
$\Nrcc$ & $\liste{r\in\RCCAH}{\po\nsubseteq r\and r\cap\left(\tpp\cup\ntpp\right)\neq\vide\and r\cap\left(\tppi\cup\ntppi\right)\neq\vide}$\tabularnewline
\hline 
$\NPrcc$ & $\Nrcc\cup\liste{r_{1}\cup\ec\cup r_{2}\cup\eq}{r_{1}\in\left\{ \vide,\dc\right\} \and r_{2}\in\left\{ \ntpp,\ntppi\right\} }$\tabularnewline
\hline 
$\Prcc$ & $\RCCAH\backslash\NPrcc$\tabularnewline
\hline 
$\HH$ & $\Prcc\cap\liste{r\in\RCCAH}{\ntpp\cup\eq\subseteq r\implies\tpp\subseteq r\and\ntppi\cup\eq\subseteq r\implies\tppi\subseteq r}$\tabularnewline
\hline 
$\QH$ & $\Prcc\cap\liste{r\in\RCCAH}{\left(\eq\subseteq r\and r\cap\left(\tpp\cup\ntpp\cup\tppi\cup\ntppi\right)\neq\vide\right)\implies\po\subseteq r}$\tabularnewline
\hline 
$\CH$ & $\Prcc\cap\liste{r\in\RCCAH}{\left(\ec\subseteq r\and r\cap\left(\tpp\cup\ntpp\cup\tppi\cup\ntppi\cup\eq\right)\neq\vide\right)\implies\po\subseteq r}$\tabularnewline
\hline 
\end{tabular}
\par\end{centering}
\caption{Definitions of the subsets of relations $\protect\HH$, $\protect\QH$,
and $\protect\CH$.}\label{tab:Definitions-de-Q8,H8,C8}
\end{table*}

\subsection{Multi-Algebras Framework and Topological Sequences at Neighboring
Instants}\label{subsec:Temporalisations-de-RCC8}

We recall in this section the topological temporal sequences describing
the continuous evolution of constant-size regions at neighboring instants~\cite{cohen2017temporal},
that we denote $\TRCCHsv$. We also present the basics of the \emph{multi-algebra}
framework~\cite{cohen2017checking,cohen2017temporal} from which
it is defined. It is an abstract framework including several extensions
of classical qualitative formalisms, and in particular the temporal
sequences.

\subsubsection{Projections and Relations}

Multi-algebras constitute a generalisation of non-associative binary
relation algebras. \emph{A multi-algebra} is a Cartesian product $\A=\A_{1}\times\cdots\times\A_{m}$
of non-associative relation algebras, endowed with a set of relation
operators, called \emph{projections} and denoted $\conv_{i}^{j}$,
defined from $\A_{i}$ to $\A_{j}$ for all distinct $i,j\in\indexes$.
\begin{defn}
\label{def:projection} Let $\A$ and $\A'$ be two non-associative
algebras. A \emph{projection operator}\index{projection operator}
is a function $\cconv\colon\A\to\A'$ which satisfies:

$\forall r,r'\in\A\sep\cconv(r\sunion r')=\cconv r\sunion\cconv r'$.%
\begin{comment}
avant : $\cconv r=\sbigunion_{b\atome r}\cconv b$
\end{comment}

$\forall r\in\A\sep\cconv\sinv r=\sinv{\cconv r}$ .
\end{defn}

The set of basic relations of $\A_{i}$ is simply denoted $\Base_{i}$.
In the multi-algebra context, the set $\Base$ is the \emph{set of
basic relations} of the multi-algebra $\A$, i.e. the set $\Base_{1}\times\cdots\times\Base_{m}$.

In the temporal sequences context, each algebra $\A_{i}$ corresponds
to the same relation algebra but associated with a different time
period. In addition, projections encode and are used to enforce the
possible evolution of relations over time. 
\begin{table}
\begin{centering}
\begin{tabular}{|c|c|}
\hline 
$b$ & $\vois b$\tabularnewline
\hline 
\hline 
$\dc$ & $\dc\cup\ec$\tabularnewline
\hline 
$\ec$ & $\dc\cup\ec\cup\po$\tabularnewline
\hline 
$\po$ & $\ec\cup\po\cup\tpp\cup\tppi\cup\eq$\tabularnewline
\hline 
$\tpp$ & $\po\cup\tpp\cup\ntpp$\tabularnewline
\hline 
$\ntpp$ & $\tpp\cup\ntpp$\tabularnewline
\hline 
$\eq$ & $\po\cup\eq$\tabularnewline
\hline 
\end{tabular}
\par\end{centering}
\caption{Neighboring relations of the basic relations of $\protect\RCCH$ with
constant-size regions.}\label{tab:Correspondances-des-relations}
\end{table}

\begin{defn}
The operator $\vois$ from $\RCCAH$ to $\RCCAH$ is the projection
satisfying the Table~\ref{tab:Correspondances-des-relations}.
\end{defn}

The projection $\vois$ corresponds to the neighbourhood graph of
$\RCCH$ (which is described in Figure~\ref{fig:Graphe-de-voisinage}.a).
Thus, $b\subseteq\vois b'$ if and only if $b$ and $b'$ are neighbours.
For instance, $\eq\nsubseteq\vois\dc$ because it is not possible
that a pair of regions evolves continuously by satisfying $\dc$ at
an instant and then $\eq$ at a successive instant without satisfying
an intermediate (different) relation between these two instants. Obviously,
projections also make it possible to convert relations from one qualitative
formalism to another. For example, the projections $\conv_{\PA}^{\RCCH}$
and $\conv_{\RCCH}^{\PA}$ defined in Table~\ref{tab:Projections-size}
allow one to convert a relation from RCC8 to the point algebra interpreted
on the size of regions ($X<Y$ means the size of the region $X$ is
less than the size of the region $Y$) and vice versa. 
\begin{table}
\begin{centering}
{\large{}{}}%
\begin{tabular}{|c|c|c|c|c|c|c|}
\hline 
{\large{}{}$b$} & {\large{}{}$\tpp$} & {\large{}{}$\ntpp$} & {\large{}{}$\po$} & {\large{}{}$\ec$} & {\large{}{}$\dc$} & {\large{}{}$\eq$}\tabularnewline
\hline 
{\large{}{}$\conv_{\RCCH}^{\PA}b$} & {\large{}{}$<$} & {\large{}{}$<$} & {\large{}{}$\B_{\PA}$} & {\large{}{}$\B_{\PA}$} & {\large{}{}$\B_{\PA}$} & {\large{}{}$=$}\tabularnewline
\hline 
\end{tabular}
\par\end{centering}
\begin{centering}
{\scriptsize{}{}}%
\begin{tabular}{|c|c|c|}
\hline 
{\scriptsize{}{}$b$} & {\scriptsize{}{}$<$} & {\scriptsize{}{}$=$}\tabularnewline
\hline 
{\scriptsize{}{}$\conv_{\PA}^{\RCCH}b$} & {\scriptsize{}{}$\tpp\cup\ntpp\cup\po\cup\ec\cup\dc$} & {\scriptsize{}{}$\eq\cup\po\cup\ec\cup\dc$}\tabularnewline
\hline 
\end{tabular}
\par\end{centering}
\caption{Projections of basic relations between $\protect\RCCH$ and $\protect\PA$
relations for regions size.}\label{tab:Projections-size}
\end{table}

A \emph{relation} of a multi-algebra is an $m$-tuplet of classical
relations. By adding semantics, i.e. a universe $\U$ and a particular
interpretation function $\varphi$, we obtain a qualitative formalism
said \emph{sequential formalism} (also called \emph{loosely combined}),
whose definition will be recalled later. 
\begin{example}
To illustrate the previous concepts and to provide intuition about
$\TRCCHsv$, we details some examples (in the next subsection, we
will formalize $\TRCCHsv$). Recall that $\TRCCHsv$ allows one to
describe temporal sequences of constant-size regions at specific neighboring
instants, denoted $t_{1},\ldots,t_{m}$. The Cartesian product of
the multi-algebra $\A$ of $\TRCCHsv$ is $\RCCAH^{m}$ where $m$
is the length of the chosen sequences. Let $i\in\indexes$ , $R_{i}$
is the relation of $\RCCH$ which must be satisfied at the instant
$t_{i}$. An example with $m=3$ of $\TRCCHsv$ relations is $\left(\tpp\cup\tppi,\po\cup\eq,\ec\cup\dc\right)$.
On the one hand, this relation means that one of the two regions is
included tangentially in the other at $t_{1}$ (i.e. $R_{1}$ is satisfied),
then they overlap or are equal at $t_{2}$ (i.e. $R_{2}$ is satisfied)
and finally they are disjoint at $t_{3}$ ($R_{3}$ is satisfied).
On the other hand, since we are in the context of neighboring instants,
this relation means that between $t_{1}$ and $t_{2}$ the regions
satisfy either the basic relation being satisfied at the instant $t_{1}$
(i.e. $\tpp$ or $\tppi$) or the one being satisfied at the instant
$t_{2}$ (i.e. $\po$ or $\eq$) and between $t_{2}$ and $t_{3}$
they satisfy either the basic relation being satisfied at the instant
$t_{2}$ (i.e. $\po$ or $\eq$) or the one being satisfied at the
instant $t_{3}$ (i.e. $\ec$ or $\dc$). This additional constraint
is named \emph{continuity without intermediary relation} (it is also
called \emph{continuous qualitative change})\emph{~}\cite{cohen2017temporal,westphal2013transition}.
This constraint imposes that all changes of relations between regions
must be described by the sequence of relations $R$. In other words,
no change of relation occurs between each pair of instants $t_{i}$
and $t_{i+1}$ except the transition from the basic relation satisfied
at the instant $t_{i}$ towards the basic relation satisfied at the
instant $t_{i+1}$. 
\end{example}

\subsubsection{Multi-algebra and Relation Operators}

All multi-algebras have operators on their relations, namely \emph{intersection},
\emph{union}, \emph{converse}, and \emph{composition}, which are defined
componentwise. For example, the intersection of $R$ and $R'$, $R\cap R'$,
is defined by $\left(R\cap R'\right)_{i}=R_{i}\cap R_{i}'$ for all
$i\in\indexes$.

They also have a fifth operator on their relations: the \emph{projection
closure}.
\begin{defn}
\label{def:cloture-par-proj}Let $\A$ be a finite multi-algebra and
$R\in\A$.

The \emph{\index{projection closure@\emph{projection closure}} projection
closure} of $R\in\A$, denoted by $\cconv R$, is obtained from $R$
by iteratively replacing each $R_{j}$ by $R_{j}\sinter(\conv_{i}^{j}R_{i})$
for all distinct $i,j\in\indexes$ until a fixed point is reached.
\end{defn}

This last operator refines relations by removing classic basic relations
which are impossible to satisfy. In the context of $\TRCCHsv$, projection
closure enforces continuity without intermediary relation and relative
size preservation. For example, projection closure of $\left(\tpp\cup\ntpp\cup\tppi\cup\ntppi,\po\cup\eq,\ec\cup\dc,\leq\right)$
is $\left(\tpp,\po,\ec,<\right)$, since, in particular no transition
from $\po$ and from $\eq$ to $\dc$ is continuous without intermediary
relation and regions cannot have the same size since at the first
instant, one is included in the other. Projection closure removes
such impossibilities. Relations closed under projection, i.e. satisfying
$\conv\left(R\right)=R$, are said \emph{$\conv$-closed}. Remark
that projection closure can be seen as a kind of arc-consistency.

\subsubsection{Constraint Networks and Algebraic Closure}

In the context of multi-algebras, descriptions are \emph{(qualitative
constraint) network}s. A network over a multi-algebra $\A$ is a set
of variables $\E$ and a function $N$ associating with each pair
of variables $(x,y)\in\E^{2}$ such that $x\neq y$ a relation of
$\A$ and satisfying $N(x,y)=\inv{N(y,x)}$ for all distinct $x,y\in\E$.
A single constraint network whose relations are sequences of relations,
i.e. relations of a multi-algebra can thus represent a sequence of
classical constraint networks. The relation $N(x,y)$ is denoted more
succinctly by $N^{xy}$. Sometimes, it is useful to refer to the ``subnetwork''
associated with the index $i\in\I$ of a network $N$. This subnetwork
is denoted $N_{i}$ and is defined by $\left(N_{i}\right)^{xy}=\left(N^{xy}\right)_{i}$
for all distinct $x,y\in\E$. When $N$ is a temporal sequence, $N_{i}$
describes the relations of the sequence at the instant $t_{i}$. Similarly,
the set $\liste{R_{i}}{R\in\S}$, with $\S\subseteq\A$, is denoted
$\S_{i}$, and corresponds to the subset of relations in $N_{i}$.
A network $N$ is \emph{over} a relation subset $\S\subseteq\A$ if
for all distinct $x,y\in\E$, $N^{xy}\in\S$. A \emph{scenario} is
a network over $\Base$.

The \emph{algebraic closure} is the reasoning operator on networks.
It applies the operators of the multi-algebra, and thus propagates
information within the network by making inferences, which refines
relations. $\ca\left(N\right)$ denotes the algebraic closure of $N$.
For networks which represent temporal sequences, the algebraic closure
propagates information at each instant and between the different instants.
A relation $R$ \emph{refines} a relation $R'$ if $R_{i}\subseteq R'_{i}$
for all $i\in\I$. More generally, $N$ \emph{refines} $N'$, which
is denoted $N\subseteq N'$, if for all distinct $x,y\in\E$, $N^{xy}\subseteq\left(N'\right)^{xy}$.
We denote $B\in R$ if and only if $B\subseteq R$ and $B$ is basic.
Algebraic closure closes networks under composition and under projection:

\label{def:La-cl=00003D0000F4ture-alg=00003D0000E9brique}Let $N$
be a network over a finite multi-algebra. 
\begin{defn}
The \emph{algebraic closure\index{algebraic closure} of $N$} is
the (algebraically closed) network obtained by applying the following
operations: 
\[
\begin{array}{c}
N^{xz}\leftarrow\cconv N^{xz}\\
N^{xz}\leftarrow N^{xz}\sinter(N^{xy}\scomp N^{yz})
\end{array}
\]
The first update applies to every pair of distinct variables $x,z\in\E$.
The second applies to every triple of distinct variables $x,y,z\in\E$.
Updates continue until a fixed point is reached.
\end{defn}

A network $N$ is said \emph{$\comp$-closed} if it is closed under
composition, i.e. for all distinct $x,y,z\in\E$, $N^{xz}\subseteq N^{xy}\comp N^{yz}$.
A network $N$ is called \emph{algebraically closed} if it is \emph{$\comp$-closed},
and if each of its relations $N^{xy}$ is closed under projection,
i.e. for all distinct $i,j\in\I$, $N_{j}^{xy}\subseteq\conv_{i}^{j}N_{i}^{xy}$.

\subsubsection{Consistency and Satisfiability\emph{}}\label{subsec:Consistency-and-Satisfiability}

We are now interested in the semantics of relations and networks,
which are based on the definition of sequential formalism:
\begin{defn}
\label{defn:combined formalisms} A \emph{(qualitative) sequential
formalism i}s a triple $(\A,\U,\I)$, where $\A$ is a finite multi-algebra,
$\U$ is a non-empty set, the \emph{universe}, and $\I$ is a function
$\I\colon\A\to2^{\U\times\U}$, the \emph{interpretation function},
satisfying, for all $R,R'\in\A$, the following properties: 
\begin{align*}
\begin{gathered}\begin{aligned}\I(\cconv R) & =\I(R)\\
\I(\sinv R) & =\overline{\I(R)}
\end{aligned}
\\
\I\bigl(\ctrois{\svide}{\ldots}{\svide}\bigr)=\vide
\end{gathered}
 &  & \begin{aligned}\I(R\scomp R') & \supseteq\bigl(\I(R)\circ\I(R')\bigr)\cap\I\left(\B\right)\\
\I(R\sinter R') & =\I(R)\cap\I(R')\\
\I(R) & =\bigcup_{B\atome R}\I(B)\text{.}
\end{aligned}
\end{align*}
\end{defn}

From this semantics follows the definition of satisfiability for networks,
namely that the relations of the constraint network are satisfied: 
\begin{defn}
\label{def:coherence_multi-reseau}Let $\F=(\A,\U,\I)$ be a sequential
formalism and $N$ be a network over $\A$.

A family $\{u_{x}\}_{x\in\mathtt{E}}$ is called \emph{solution\index{solution}}
of $N$ (for $\F$) if it satisfies $(u_{x},u_{y})\in\I(N^{xy})$,
for all distinct $x,y\in\E$.

The network $N$ is said \emph{satisfiable} (or \emph{consistent})\emph{\index{satisfiable}}
(for $\F$) if there exists a solution of $N$ (for $\F$) .

The network $N$ is said unsatisfiable\emph{\index{unsatisfiable}}
(for $\F$) if it is not satisfiable (for $\F$).
\end{defn}

The most interesting sequential formalisms are those which are qualified
as \emph{complete}, i.e. when all its algebraically closed scenarios
are satisfiable. This property is fundamental for deciding satisfiability
in an algebraic way. Find semantics in order for topological sequences,
such as $\TRCCHsv$, to be complete is a complex problem (see~\cite{cohen2020tractable}).
This problem is not the subject of this article but a research perspective.

We can now give the definition of $\TRCCHsv$ (originally denoted
$\mathrm{TT_{wir,cs}}$~\cite{cohen2017temporal}), which is an example
of a sequential formalism. $\TRCCHsv$ is a set of dynamic topological
relations between regions of constant size evolving during a particular
time interval. $\TRCCHsv$ decomposes in the form of a triplet: the
multi-algebra $\A$ is the algebraic structure of these relations,
the universe $\U$ is the set of possible values for the variables
and thus continuous functions from the time interval to constant-size
regions, and $\I$ is the function which interprets the algebraic
relations in concrete relation on $\U$. The semantics of $\TRCCHsv$
is based on a \emph{topological region space,} which is required to
formalize the notion of continuous evolutions for regions, i.e. evolutions
are continuous functions from a time interval to a set of regions
(see~\cite{cohen2020tractable} for the corresponding definition
and more details about the formalization of evolutions of regions
; what must be remembered is that there are several possible types
of evolutions and that we place ourselves in the context of a \emph{good}
type of evolution, i.e. a topological region space such that $\TRCCHsv$
is a \emph{complete} sequential formalism (see Section~\ref{subsec:Consistency-and-Satisfiability})). 
\begin{defn}
\label{exa:La-topologie-temporaliser} Let $t_{1},\ldots,t_{l}\in\mathbb{R}$
be consecutive instants and $(\R,T)$ be a topological region space
such that $\TS$ is a a topological space, $\R$ is a set of regions
of $\TS$, and $\left(\TS,\R,\mu\right)$ is a measure space.

$\TRCCHsv$ is the triplet $\left(\A,\U,\varphi\right)$ where:

$\A$ is $\RCCAH^{l}\times\PA$ equipped with the projections $\conv_{i}^{j}$
fully defined by $\conv_{i}^{j}b=\vois b$ if $\left|j-i\right|=1$,
$\conv_{i}^{l+1}b=\conv_{\RCCH}^{\PA}b$, $\conv_{l+1}^{i}b=\conv_{\PA}^{\RCCH}b$,
and $\conv_{i}^{j}b=\B_{\RCCH}$ otherwise, for all $b\in\Base_{\RCCH}$,
all $b'\in\Base_{\PA}$ and $i,j\in\left\{ 1,\ldots,l\right\} $ with
$\conv_{\PA}^{\RCCH}$ and $\conv_{\RCCH}^{\PA}$ defined in Table~\ref{tab:Projections-size},

$\U$ is the set of continuous functions from $[t_{1},t_{l}]$ to
the set of regions $\R$ whose values have a constant size over time,
i.e. $\U=\liste{f\in\mathcal{C}\left([t_{1},t_{l}],\R\right)}{\forall t\in]t_{1},t_{l}],\ \mu\left(f\left(t\right)\right)=\mu\left(f\left(t_{1}\right)\right)}$,
and

$\varphi$ is the function from $\A$ to $2^{\U\times\U}$ such that
for all $R\in\A$, $\varphi\left(R\right)$ is the set of pairs of
functions $\left(f,f'\right)\in\U\times\U$ satisfying at each instant
$t_{i}$ the relation $R_{i}$ (i.e. $\forall i\in\left\{ 1,\ldots,l\right\} \ \left(f\left(t_{i}\right),f'\left(t_{i}\right)\right)\in\varphi_{\RCCH}\left(R_{i}\right)$),
satisfying the relative size relation $\left(f\left(t_{1}\right),f'\left(t_{1}\right)\right)\in\varphi_{\mathrm{QS}}\left(R_{m}\right)$
with $\varphi_{\mathrm{QS}}$ the interpretation function of $\PA$
in terms of regions, and satisfying no intermediary relations between
each instants $t_{i}$ and $t_{i+1}$ (i.e. during each $[t_{i},t_{i+1}]$
a basic relation is satisfied, then another, formally: for all $i\in\left\{ 1,\ldots,l-1\right\} $
there exist $\tau\in[t_{i},t_{i+1}]$ and $b,b'\in\Base_{\RCCH}$
such that at each instant $t\in[t_{i},\tau[$, $\left(f\left(t\right),f'\left(t\right)\right)\in\varphi_{\RCCH}\left(b\right)$,
at each instant $t\in]\tau,t_{i+1}]$, $\left(f\left(t\right),f'\left(t\right)\right)\in\varphi_{\RCCH}\left(b'\right)$,
and that $\left(f\left(\tau\right),f'\left(\tau\right)\right)\in\varphi_{\RCCH}\left(b\cup b'\right)$),
with $\varphi_{\RCCH}$ the interpretation function of $\RCCH$.
\end{defn}

\begin{rem}
A description for $\TRCCHsv$ is thus a constraint network whose the
relations belongs to $\TRCCHsv$.

\label{sec:Discussion-sur-la} Note that $\TRCCHsv$ is not necessarily
a sequential formalism (i.e. its reasoning operators are not necessarily
correct: reasoning operators could remove some solutions). To be a
sequential formalism, the evolution of regions corresponding to the
chosen topological region space (i.e. the chosen possible evolutions)
must be compatible with the classical neighbourhood graph of $\RCCH$
with constant-size regions (see~\cite{cohen2020tractable} and \cite{davis2001continuous}). 
\end{rem}

A relation $R$ is \emph{trivially unsatisfiable} if there exists
$i\in\I$ such that $R_{i}=\vide$. Note that a relation which is
not trivially unsatisfiable can be \emph{unsatisfiable}, i.e. $\varphi\left(R\right)=\vide$.
This is the case of $\left(\po,\po,\dc,<\right)$. A relation is \emph{$\conv$-consistent}
when it is $\conv$-closed and it is not trivially unsatisfiable.
A network is \emph{trivially unsatisfiable }when there exists distinct
$x,y\in\E$ such that $N^{xy}$ is a trivially unsatisfiable relation.
A network $N$ is said \emph{$\comp$-consistent}, if it is \emph{$\comp$}-closed
and not trivially inconsistent. In the literature, \emph{$\comp$}-consistency
is often conflated with \emph{path-consistency}, because for some
formalisms they are equivalent~\cite{renz2005weak}. An algebraically
closed network that is not trivially unsatisfiable is said to be \emph{algebraically
consistent} (\emph{alge. consistent}).

Note that the problem of calculating the deductive closure has been
studied in the context of multi-algebras~\cite{cohenminimality},
and as in the classical framework, it is closely related to the problem
of satisfiability.

\subsubsection{Tractable Subclasses}

By restricting networks to some relation subsets $\S$, we get the
fundamental property: if the algebraic closure of a network over $\S$
is algebraically consistent, then this network is satisfiable. Such
subsets are \emph{algebraically tractable}: with an algebraically
tractable subset $S$, deciding the satisfiability of a network over
$S$ only requires to verify that its algebraic closure is not trivially
inconsistent. Subsets satisfying particular properties are of interest
in the search for algebraically tractable subset (in particular, some
different subsets have the same expressiveness)~\cite{ligozat2013qualitative}.
A subset $\S\subseteq\A$ is a \emph{subclass} when it is closed under
intersection, converse, and composition (i.e. for all $R,R'\in\S$,
we have $R\cap R'\in\S$, $\inv R\in\S$, and $R\comp R'\in\S$).\emph{
}Subsets containing all the basic relations ($\S$ such that $\Base\subseteq\S$)
are said \emph{basic}. Basic subclasses are also called \emph{subalgebras}.
We say that a subset $\S\subseteq\A$ is \emph{$\conv$-closed} when
for all $R\in\S$, $\conv(R)\in\S$. Finally, a subset $\S$ is said
\emph{Cartesian} if $\S=\S_{1}\times\cdots\times\S_{m}$ where $\S_{i}=\liste{R_{i}}{R\in\S}$
with $i\in\indexes$. Weaker properties than subclasses and basic
subsets have also been studied, namely \emph{$\icclo$}
subsets and atomizable subsets. A subset $\S$ of a multi-algebra
$\A$ is \emph{$\icclo$} if for all $R,R',R''\in\S$, we have $\left(R\scomp R'\right)\cap R''\in\S$.
A subset $\S$ of a multi-algebra $\A$ is \emph{atomizable} if for
all satisfiable $R\in\S$, there exists a satisfiable basic relation
$B\in\S$ such that $B\subseteq R$.

\subsubsection{Minimality}\label{subsec:Minimalit=00003D0000E9-et-redondance}

A related problem to the satisfiability problem is the \emph{minimality
problem}, also called deductive closure problem, minimal labeling
problem, and maximum information deduction problem~\cite{beek1990exact,gerevini2011computing,liu2012solving,chandra2005minimality,amaneddine2013minimal,bessiere1996global,gerevini1995computing,amaneddine2012path,long2015distributive}.
Minimality is a classical concept, which has also been extended in
the framework of multi-algebras~\cite{cohenminimality}. Its classic
version is one of the assumptions of the first tractability theorem.
We therefore briefly present here the classic framework.

Calculate the \emph{minimal network} of a network $N$ is determining
the smallest network $M\subseteq N$ having the same solutions as
$N$. The network $M$ contains all the information that can be inferred
from $N$. The number of basic relations between each pair of entities
is thus minimal. 
\begin{defn}
\label{def:minimalite}A network $N$ is\emph{ minimal\index{minimal network}}
when for all distinct $x,y\in\E$ and for all basic relation $b\in N^{xy}$,
there exists a satisfiable scenario $S\subseteq N$ such that $S^{xy}=b$.
\end{defn}

\begin{defn}
The \emph{minimal network of a network} $N$ is the network $M\subseteq N$
such that $M$ is minimal and that all solution $\{u_{x}\}_{x\in\E}$
of $N$ is solution of $M$.
\end{defn}

\begin{example}
A non-minimal network $N$ and a minimal network $M$ over the point
algebra are illustrated in Figure~\ref{fig:contre_ex_van_beek}.
Actually, $M$ is the minimal network of $N$. 
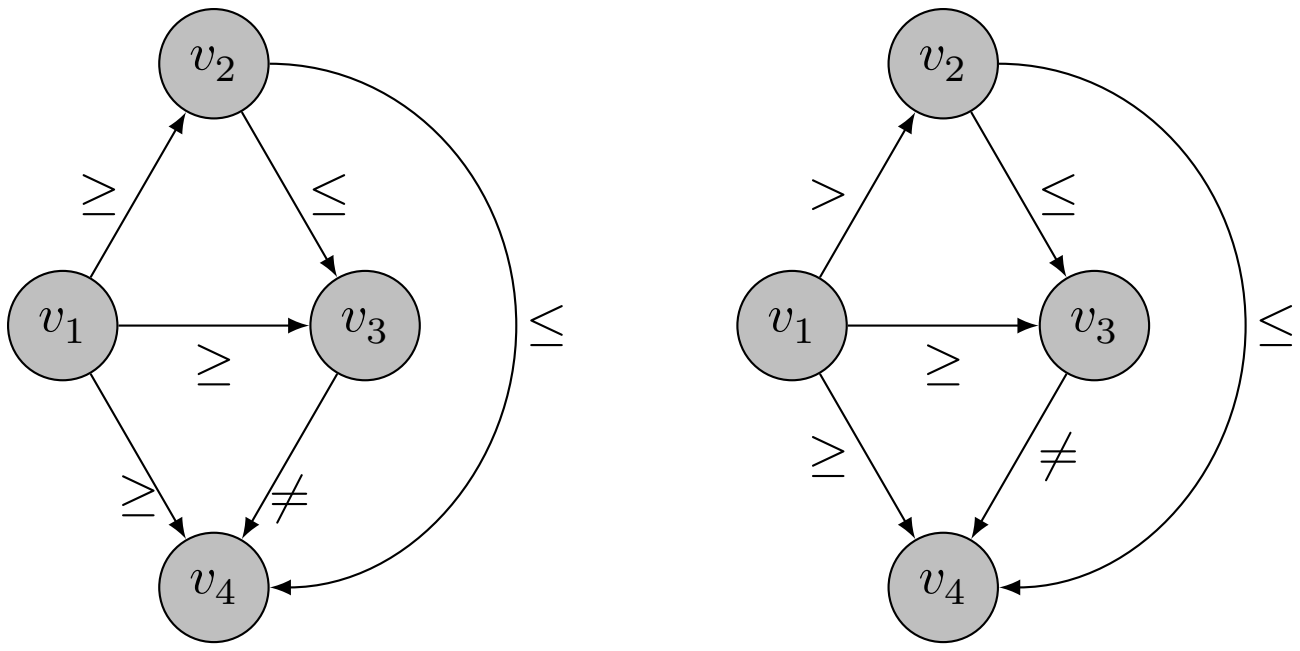
\begin{figure}
\begin{tikzpicture}
\node[draw,circle,fill=gray!50] (v1)at(0.5,0) {$v_1$};
\node[draw,circle,fill=gray!50] (v2)at(1.5,1.732) {$v_2$};
\node[draw,circle,fill=gray!50] (v3)at(2.5,0) {$v_3$};
\node[draw,circle,fill=gray!50] (v4)at(1.5,-1.732) {$v_4$};
\draw[->,>=latex] (v1) -- (v2) 
node[left, midway]{$\geq$};

\draw[->,>=latex] (v2) -- (v3) 
node[right, midway]{$\leq$};

\draw[->,>=latex] (v1) -- (v3) 
node[below, midway]{$\geq$};
 
\draw[->,>=latex] (v1) -- (v4) 
node[below, midway]{$\geq$};

\coordinate (n) at (3.5,0);
\draw[->,>=latex] (v2) to[out=0,in=90] (n) to[out=-90,in=-0] (v4);

\node[shift={(2mm,0)}] (label) at (n) {$\leq$};

\draw[->,>=latex] (v3) -- (v4) 
node[below, midway]{$\neq$};
\end{tikzpicture}~~~~~~~~~~~~~~~\begin{tikzpicture}
\node[draw,circle,fill=gray!50] (v1)at(0.5,0) {$v_1$};
\node[draw,circle,fill=gray!50] (v2)at(1.5,1.732) {$v_2$};
\node[draw,circle,fill=gray!50] (v3)at(2.5,0) {$v_3$};
\node[draw,circle,fill=gray!50] (v4)at(1.5,-1.732) {$v_4$};
\draw[->,>=latex] (v1) -- (v2) 
node[left, midway]{$>$};

\draw[->,>=latex] (v2) -- (v3) 
node[right, midway]{$\leq$};

\draw[->,>=latex] (v1) -- (v3) 
node[below, midway]{$\geq$};

\draw[->,>=latex] (v1) -- (v4) 
node[left, midway]{$\geq$};

\coordinate (n) at (3.5,0);
\draw[->,>=latex] (v2) to[out=0,in=90] (n) to[out=-90,in=-0] (v4);
\node[shift={(2mm,0)}] (label) at (n) {$\leq$};

\draw[->,>=latex] (v3) -- (v4) 
node[right, midway]{$\neq$};
\end{tikzpicture} \centering{}\caption{A minimal network over $\protect\PA$ to the left and its minimal
network to the right ; the basic relation $\protect\contrainte{v_{1}}={v_{2}}$
does not belong to any satisfiable scenario.}\label{fig:contre_ex_van_beek}
\end{figure}

Computing the minimal network consists of removing all the \emph{unrealizable}
basic relations. This operation refines all the relations to the maximum,
without the set of solutions being changed. Thus, the algebraic closure
is a candidate of choice to solve this problem. However, in general,
the algebraic closure does not calculate the minimal network, but
only a network $N'$ such that 
\[
M\subseteq N'\subseteq N\text{.}
\]
Note that computing the minimal network allows one to decide satisfiability.
Indeed, a network is satisfiable if and only if its minimal network
is not trivially inconsistent. An interesting special case is that
of subclasses whose algebraic closure calculates the minimal network. 
\end{example}

\begin{defn}
\label{def:classe_minimale}A subset $\S$ is \emph{minimal\index{minimal subset}}
when the algebraic closure of any network $N$ over $\S$ is the minimal
network of $N$.
\end{defn}

A minimal subclass is therefore algebraically tractable. Unfortunately,
the converse is not generally true. The point algebra is, for example,
not minimal. Let $\PAs$ be the subclass containing the empty and
universal relations, the three basic relations $<$, $=$, and $>$,
and the disequality relation $\neq$. 
\begin{prop}
[\cite{long2015distributive}] \label{prop:sous-classes-classiques-id-scenarisables}
$\PAs$ is minimal.
\end{prop}

\subsubsection{Theorems of Tractability}\label{subsec:Theorems-of-Tractability}

A list of conditions ensuring algebraic tractability has been identified~\cite{cohen2017checking}
within the slicing and refinement theorems. We present them in this
section.

The refinement theorem performs a reduction from one tractable subset
to another thanks to the preservation of the property of being algebraically
consistent when applying a particular transformation. Thus, one of
the conditions ensuring algebraic tractability is \emph{algebraic
stability through a refinement} $H$ (a \emph{refinement} $H$ is
a function from $\A$ to $\A$ satisfying $H\left(R\right)\subseteq R$
and $H(R)$ is not trivially inconsistent if $R$ is not trivially
inconsistent). A subset $\S\subseteq\A$ is algebraically stable by\emph{
$H$} when for any algebraically consistent network $N$ over $\S$,
the network $H\left(N\right)$ is also algebraically consistent, with
$H\left(N\right)$ the network obtained from $N$ by substituting
each relation $N^{xy}$ by $H\left(N^{xy}\right)$.

We can now present the refinement theorem. 
\begin{thm}
\label{thm:affinement} Let $\F=(\A,\U,\I)$ be a sequential formalism,
$\S$ and $\S'$ be two subsets of $\A$, and $H$ be a refinement
from $\S$ to $\S'$. If the following conditions are satisfied:

(A1) $\S$ is algebraically stable through $H$ ;

(A2) alge. consistent networks over $\S'$ are satisfiable ;

then alge. consistent networks over $\S$ are also satisfiable.

If, in addition, $\S$ is a $\cconv$-closed subclass, then $\S$
is algebraically tractable.
\end{thm}

In contrast, the slicing theorem allows one to show the tractability
of combinations of tractable classical subalgebras. Each combined
subalgebra must verify in particular the property of being minimal.

Another condition is required by the theorem: the combined subalgebra
must be \emph{dissociable}\footnote{A dissociable subalgebra is also called a \emph{simple }subalgebra.}.
A subset $\S$ of a finite multi-algebra is said to be \emph{dissociable}
when every network over $\S$ is dissociable. A network is said \emph{dissociable}
when closing it under projection then under composition makes it either
algebraically consistent or trivially inconsistent.

We can now present the slicing theorem: 
\begin{thm}
\label{thm:combination} Let $\S$ be a $\icclo$ atomizable subset
of a sequential formalism $\F=(\A,\U,\I)$ whose algebraically closed
scenarios over $\A$ are satisfiable. If the following conditions
are satisfied:

(D1) each slice $\S_{i}$ is minimal ;

(D2) $\S$ is dissociable ;

(D3) all $\cconv$-consistent relation $R\in\S$ is satisfiable

then algebraically consistent networks over $\S$ are satisfiable.

Moreover, if $\S$ is $\cconv$-closed then $\S$ is algebraically
tractable.
\end{thm}

\subsubsection{Classical Refinements}

$\RCCH$ has two key refinements: one of them is $h_{\HH}\left(r\right)=\a{\tppi}\left(\a{\tpp}\left(\a{\po}\left(\a{\ec}\left(\a{\dc}\left(r\right)\right)\right)\right)\right)$
with $b\in\Base$ and $\a b$ the function from $\RCCAH$ to $\RCCAH$
defined by $\a b\left(r\right)=b$ if $b\subseteq r$ and $\a b\left(r\right)=r$
otherwise. The second refinement is $h_{\CH}\left(r\right)=\a{\tppi}\left(\a{\tpp}\left(\a{\ntppi}\left(\a{\ntpp}\left(\a{\po}\left(\a{\dc}\left(r\right)\right)\right)\right)\right)\right)$.
The $\RCCH$ classical subalgebras $\HH$ and $\QH$ are algebraically
stable by $h_{\HH}$~\cite{renz1999maximal}. Moreover, for every
$r\in\HH\cup\QH$ such that $r\neq\vide$, $h_{\HH}\left(r\right)\in\Base_{\RCCH}$~\cite{renz1999maximal}.
In the proofs of this paper, we consider the multi-algebra refinement
$H_{\S}$ defined by $H_{\S}\left(R\right)_{i}=h_{\HH}\left(R_{i}\right)$
if $S_{i}\subseteq\HH$ or $S_{i}\subseteq\QH$, and $H_{\S}\left(R\right)_{i}=h_{\PA}\left(R_{i}\right)$
if $S_{i}\subseteq\PA$, with $R\in S$, and $h_{\PA}$ the classical
refinement from $\PA$ to $\PAmax$ (described in the previous section).
The refinement $H_{\S}$ is called a \emph{multi-refinement,} as it
is of the following form: $H(R)=\left(h_{1}\left(R_{1}\right),\ldots,h_{m}\left(R_{m}\right)\right)$.

\section{Simplification Properties}\label{sec:Simplification-and-Generalizatio-1}

We now identify stronger properties to those of tractability theorems
allowing to simplify the application of these theorems. We start by
identifying a property stronger than dissociativity, that we call
being \emph{complete multipartite}, and we show an example of a subset
verifying such a property, which will be used in the rest of this
article. Then, we will identify properties stronger than the fact
that a subset is closed under projection and that a subset is algebraically
stable through projection. These stronger properties will also be
used to identify algebraically tractable subsets for topological temporal
sequences in the sequel of this paper.

We begin by defining being complete multipartite. 
\begin{defn}
A subset is said \emph{complete multipartite} if all its relations
$R$ closed under projection are \emph{complete multipartite}, i.e.
for all distinct $i,j\in\indexes$, for all basic relation $b\subseteq R_{i}$
and all basic relation $b'\subseteq R_{j}$, we have $b'\subseteq\cconv_{i}^{j}b$
and $b\subseteq\cconv_{j}^{i}b'$.
\end{defn}

We now show that being complete multipartite guarantees that two of
the hypotheses of the slicing theorem are always satisfied. 
\begin{prop}
\label{prop:libre-1}Let $\S$ and $\S'$ two $\cconv$-closed subsets
of a complete sequential formalism $\left(\A,\U,\I\right)$.

If $\S$ is complete multipartite then

for all $\cconv$-consistent $R\in\S$ and all $R'\subseteq R$, $R'$
is not trivially inconsistent implies $R'$ is $\cconv$-consistent.

$\S$ is dissociable ;

(D3) is satisfied for all refinement:
\begin{prop}
For any refinement $H$ of $\A$ and for all $\cconv$-consistent
relation $R$ of $\S$, the relation $H(R)$ is satisfiable. Moreover,
all $\cconv$-consistent relation $R$ of $\S$ is satisfiable.
\end{prop}

\end{prop}

\begin{proof}
Let $\S$ be a $\cconv$-closed complete multipartite subset of a
complete sequential formalism $\left(\A,\U,\I\right)$. 

We show that for all $\cconv$-consistent $R\in\S$ and all $R'\subseteq R$,
$R'$ is not trivially inconsistent implies $R'$ is $\cconv$-consistent.
Let $R\in\S$ be a $\cconv$-consistent relation and $R'\subseteq R$.
We suppose that $R'$ is not trivially inconsistent. Since $\S$ is
complete multipartite, for all distinct $i,j\in\indexes$, for all
basic relation $b\subseteq R'_{i}$ and all basic relation $b'\subseteq R'_{j}$,
we have $b'\subseteq\cconv_{i}^{j}b$ and $b\subseteq\cconv_{j}^{i}b'$.
Therefore, $R'_{j}\subseteq\cconv_{i}^{j}R'_{i}$ and $R'_{i}\subseteq\cconv_{j}^{i}R'_{j}$.
Thus, by definition, $R'$ is closed under projection. Since it is
trivially inconsistent, it is more precisely $\cconv$-consistent. 

We show that $\S$ is dissociable. Let $N'$ be a network over $\S$.
The closure of $N'$ under projection, that we denote by $N$, is
still over $\S$ (since $\S$ is $\cconv$-closed). It is sufficient
to show that the closure of $N$ under composition, denoted $\scomp N$,
is algebraically consistent or trivially inconsistent to prove that
$\S$ is dissociable. We suppose that $\scomp N$ is not trivially
inconsistent and we show that $\scomp N$ is algebraically consistent.
Since $\scomp N$ is not trivially inconsistent, $N$ is not trivially
inconsistent and thus $N$ is $\cconv$-consistent. By using the previously
shown property, since $\scomp N\subseteq N$ and $\scomp N$ is not
trivially inconsistent, $\scomp N$ is $\cconv$-consistent. Thus,
since $\scomp N$ is closed under composition, it is algebraically
consistent. 

We show that for any refinement $H$ of $\A$ and for all $\cconv$-consistent
relation $R$ of $\S$, the relation $H(R)$ is satisfiable Let $R\in\S$
be a $\cconv$-consistent relation and let $H$ be a refinement of
$\A$. Let $B$ be a basic relation such that $B\subseteq H(R)$ ($B$
exists since $H(R)$ is not trivially inconsistent by definition of
refinement). Since $B\subseteq H(R)\subseteq R$ and $\S$ is complete
multipartite, we have for all distinct $i,j\in\indexes$, $B_{j}\subseteq\cconv_{i}^{j}B_{i}$
and $B_{i}\subseteq\cconv_{j}^{i}B_{j}$. In other words, $B$ is
closed under projection. Since the sequential formalism is complete,
$B$ is satisfiable. Therefore, $H(R)$ is satisfiable (as $B\subseteq H(R)$). 

We show that all $\cconv$-consistent relation $R$ of $\S$ is satisfiable.
This property follows directly from the previous property with $H$
being the identity function. 
\end{proof}
We now give an example of a subclass being complete multipartite.
This example will allows one to identify much larger algebraically
tractable subsets later in this article.
\begin{prop}
\label{lem:rcc8xPA_bipartite_and_closed-1}$\left(\Base_{\RCCH}\cup\left\{ \left(\vide,\ldots,\vide\right)\right\} \right)^{m-1}\times\PA$
is complete multipartite.

$\left(\Base_{\RCCH}\cup\left\{ \left(\vide,\ldots,\vide\right)\right\} \right)^{m-1}\times\PA$
is a $\cconv$-closed $\icclo$ atomizable subset.
\end{prop}

\begin{proof}
Let $\S=\left(\Base_{\RCCH}\cup\left\{ \left(\vide,\ldots,\vide\right)\right\} \right)^{m-1}\times\PA$.
First, we show that $\S$ is complete multipartite, i.e. for all $R\in\S$
closed under projection, for all distinct $i,j\in\indexes$, for all
basic relation $b\subseteq R_{i}$ and all basic relation $b'\subseteq R_{j}$,
we have $b'\subseteq\cconv_{i}^{j}b$ and $b\subseteq\cconv_{j}^{i}b'$.

Let $R\in\S$ closed under projection. If $R$ is trivially inconsistent,
$R=\left(\vide,\ldots,\vide\right)$ and the property is satisfied
by vacuity. We suppose that $R$ is not trivially inconsistent. Thus,
$R=\left(b_{1},\dots,b_{m-1},r\right)$ with $r\in\PA\backslash\left\{ \vide\right\} $
and $b_{i}\in\Base_{\RCCH}$ for each $i\in\left\{ 1,\ldots,m-1\right\} $,
therefore $b_{i}$ is basic. Since $R$ is closed under projection,
we have by definition: for all distinct $i,j\in\indexes$, $R_{j}\subseteq\cconv_{i}^{j}R_{i}$
and $R_{i}\subseteq\cconv_{j}^{i}R_{j}$. In other words, for all
distinct $i,j\in\left\{ 1,\ldots,m-1\right\} $, $b_{j}\subseteq\cconv_{i}^{j}b_{i}$
and $b_{i}\subseteq\cconv_{j}^{i}b_{j}$ and for all $i\in\left\{ 1,\ldots,m-1\right\} $,
$r\subseteq\cconv_{i}^{m}b_{i}$ and $b_{i}\subseteq\cconv_{m}^{i}r$.
Thus, on the one hand, for all distinct $i,j\in\left\{ 1,\ldots,m-1\right\} $,
for all basic relation $b\subseteq R_{i}$ and all basic relation
$b'\subseteq R_{j}$, we have $b'\subseteq\cconv_{i}^{j}b$ and $b\subseteq\cconv_{j}^{i}b'$
($R_{i}$ and $R_{j}$ are basic). On the other hand, for all $i\in\left\{ 1,\ldots,m-1\right\} $,
for all basic relation $\hat{b}\subseteq r$, we have $\hat{b}\subseteq r\subseteq\cconv_{i}^{m}b_{i}$,
i.e. for all $i\in\left\{ 1,\ldots,m-1\right\} $, for all basic relation
$\hat{b}\subseteq r$, for all basic relation $b\subseteq R_{i}$,
we have $\hat{b}\subseteq\cconv_{i}^{m}b$ and thus $b\subseteq\cconv_{m}^{i}\hat{b}$
(since $\cconv_{i}^{m}$ and $\cconv_{m}^{i}$ are symmetric, i.e.
for all $b\in\Base_{\RCCH}$ and all $\hat{b}\in\Base_{\PA}$, $\hat{b}\subseteq\cconv_{i}^{m}b$
if and only if $b\subseteq\cconv_{m}^{i}\hat{b}$). Therefore, $R$
is complete multipartite. 

Now, we show that $\S$ is atomizable. Let $R\in\S$ be a satisfiable
relation. Thus, there exists a satisfiable basic relation $B\subseteq R$.
Since for all $i\in\left\{ 1,\ldots,m-1\right\} $, $R_{i}$ is basic,
for all $i\in\left\{ 1,\ldots,m-1\right\} $, $R_{i}=B_{i}$. Since
$\PA$ contains all the basic relations, $B_{m}\in\PA$ and thus,
$B\in\S=\left(\Base_{\RCCH}\cup\left\{ \left(\vide,\ldots,\vide\right)\right\} \right)^{m-1}\times\PA$. 

Moreover, we show that $\S$ is $\icclo$. We show first that for
all $r,r',r''\in\Base_{\RCCH}\cup\left\{ \left(\vide,\ldots,\vide\right)\right\} $,
$\left(r\scomp r'\right)\cap r''\in\Base_{\RCCH}\cup\left\{ \left(\vide,\ldots,\vide\right)\right\} $.
Since $r''\in\Base_{\RCCH}\cup\left\{ \left(\vide,\ldots,\vide\right)\right\} $
and $\left(r\scomp r'\right)\cap r''\subseteq r''$, we have $\left(r\scomp r'\right)\cap r''\in\Base_{\RCCH}\cup\left\{ \left(\vide,\ldots,\vide\right)\right\} $
($\Base_{\RCCH}\cup\left\{ \left(\vide,\ldots,\vide\right)\right\} $
is the set of the basic relations or the empty relation ; the only
relation strictly included in a basic relation is the empty relation).

In addition, since $\PA$ contains all relations, for all $r,r',r''\in\PA$,
$\left(r\scomp r'\right)\cap r''\in\PA$. Thus, $\S$ is $\icclo$. 

Finally, we show that $\S$ is $\cconv$-closed. Let $R\in\S$, we
show that $\conv\left(R\right)\in\S$. Since for all $i\in\left\{ 1,\ldots,m-1\right\} $,
$R_{i}$ is basic or $R_{i}=\vide$ and that $\conv\left(R\right)\subseteq R$,
$\conv\left(R\right)_{i}\in\S_{i}$. Since $\PA$ contains all the
relations, for all $r\subseteq R_{m}$, $r\in\PA$. Thus, $\conv\left(R\right)_{m}\in\S_{m}=\PA$.
Therefore, $\conv\left(R\right)\in\S=\left(\Base_{\RCCH}\cup\left\{ \left(\vide,\ldots,\vide\right)\right\} \right)^{m-1}\times\PA$. 
\end{proof}

\section{Study of $\protect\TRCCHsv$ Subclasses}\label{sec:-temporaliser-sans-relations-1}

In this section, we are interested in temporalized $\RCCH$ at neighboring
instants with size preservation, i.e. $\TRCCHsv$ (see Section~\ref{subsec:Temporalisations-de-RCC8}).
More precisely, we search for subclasses that are algebraically tractable.

We show that we can obtain algebraically tractable Cartesian subalgebras
of $\TRCCHsv$. For this, we prove the assumptions of the the two
tractability theorems using the stronger properties introduced previously
in this paper.

We first show that the classical tractable basic subclasses $\HH$
and $\QH$ are closed under projection: 
\begin{lem}
\label{lem:voisinage-clos-1}We have the following properties, for
all $r\in\RCCAH\backslash\Nrcc$: $\vois r\in\Prcc$ and $\vois r\in\HH\cap\QH$.
\end{lem}

\begin{proof}
From the definitions of $\HH$, $\QH$, $\Prcc$, and the projection
operator $\vois$, we derive the lemma. Let $r\in\RCCAH\backslash\Nrcc$.
On the one hand, we show that $\vois r\in\RCCAH\backslash\Nrcc$,
i.e. if $\vois r\cap\left(\tpp\cup\ntpp\right)\neq\vide$ and $\vois r\cap\left(\tppi\cup\ntppi\right)\neq\vide$
then $\po\subseteq\vois r$. If $\vois r\cap\left(\tpp\cup\ntpp\right)\neq\vide$,
then either $\tpp\subseteq r$ or $\ntpp\subseteq r$ or $\po\subseteq r$.
Since $r\in\RCCAH\backslash\Nrcc$, if $r\cap\left(\tpp\cup\ntpp\right)\neq\vide$
and $r\cap\left(\tppi\cup\ntppi\right)\neq\vide$ then $\po\subseteq r$.
We conclude, as $\po\subseteq r$ implies $\po\subseteq\vois r$.

On the other hand, we show that $\vois r\notin{\scriptstyle \liste{r_{1}\cup\ec\cup r_{2}\cup\eq}{r_{1}\in\left\{ \vide,\dc\right\} \and r_{2}\in\left\{ \ntpp,\ntppi\right\} }}$,
by showing that if $\eq\subseteq\vois r$ then $\po\subseteq\vois r$.
If $\eq\subseteq\vois r$ then either $\eq\subseteq r$ or $\po\subseteq r$.
Each case implies that $\po\subseteq\vois r$.

By proving these two properties, we have proven that $\forall r\in\RCCAH\backslash\Nrcc$,
$\vois r\in\Prcc$ . In fact, from the fact that if $\eq\subseteq\vois r$
then $\po\subseteq\vois r$, we have even proven that $\forall r\in\RCCAH\backslash\Nrcc$,
$\vois r\in\QH$.

Finally, we show that $\forall r\in\RCCAH\backslash\Nrcc$, $\vois r\in\HH$.
Let $r\in\mathbf{\RCCAH\backslash\Nrcc}$. Since $\vois r\in\Prcc$,
to show that $\vois r\in\HH$, it is sufficient to show that $\ntpp\subseteq\vois r\implique\tpp\subseteq\vois r$
and $\ntppi\subseteq\vois r\implique\tppi\subseteq\vois r$. Suppose
that $\ntpp\subseteq\vois r$. Thus, either $\tpp\subseteq r$ or
$\ntpp\subseteq r$. Therefore, in each case, $\tpp\subseteq\vois r$.
The other property is analogous. 
\end{proof}
We now show that the relations belonging to two of the classical tractable
basic subclasses $\HH$ and $\QH$ (and therefore the networks over
these subclasses) are algebraically stable for projection (we already
know that they are algebraically stable for composition). 
\begin{lem}
\label{lem:voisinage-stable-1}Let $\S\in\left\{ \HH\times\HH,\QH\times\QH,\QH\times\HH,\HH\times\QH\right\} $
be a subclass of $\TRCCHsv$ $(m=2)$ and let $R\in\S$.

If $R$ is $\conv$-consistent then $H_{\S}\left(R\right)$ is $\conv$-consistent.
\end{lem}

\begin{proof}
From the definitions of $\HH$, $\QH$, $h_{\HH}$, and the projections
of $\TRCCHsv$, we derive the lemma. 
\end{proof}
We now show that the subset of the previous section, the example of
being complete multipartite, is algebraically tractable, by using
the slicing theorem. It will serve as a basis for identifying a much
larger algebraically tractable subset using the refinement theorem
and the previous properties. 
\begin{lem}
\label{lem:BxPA_traitable-1}Let $\R$ be a topological region space
such that $\TRCCHsv$ is a complete sequential formalism.

Algebraically consistent networks over $\left(\Base\cup\left\{ \left(\vide,\ldots,\vide\right)\right\} \right)^{m-1}\times\PAs$
are satisfiable.

In fact, $\left(\Base\cup\left\{ \left(\vide,\ldots,\vide\right)\right\} \right)^{m-1}\times\PAs$
is alge. tractable.
\end{lem}

\begin{proof}
This is shown by applying the slicing theorem, using the introduced
propositions of this article and Proposition~\ref{prop:sous-classes-classiques-id-scenarisables}
for the minimality of $\PAs$ to verify its hypotheses.
\end{proof}
We now identify our result which states that two of the three maximal
tractable subalgebras of $\RCCH$, $\HH$ and $\QH$, can be combined
to obtain algebraically tractable Cartesian subalgebras (unlike the
context of variable-size regions~\cite{cohen2020tractable} where
there is no algebraically tractable Cartesian subalgebras). 
\begin{thm}
\label{prop:classes-traitables-points-1}Let $\R$ be a topological
region space such that $\TRCCHsv$ is a complete sequential formalism.
Let $\S$ be a subset of $\TRCCHsv$ satisfying $\S_{i}\in\left\{ \HH,\QH\right\} $,
$i\in\{1,\ldots,l\}$ and $\S_{l+1}=\PA$.

The subclass $\S$ is algebraically tractable.
\end{thm}

\begin{proof}
Let $\S$ be a subset of $\TRCCHsv$ as described in the statement.
We apply the refinement theorem~\cite{cohen2017checking} by checking
its hypothesis. $H_{\S}$ is a refinement from $\S$ to the set $\left(\Base\cup\left\{ \left(\vide,\ldots,\vide\right)\right\} \right)^{l}\times\PAmax$
(see Section~\ref{subsec:Temporalisations-de-RCC8} for the definition
of $H_{\S}$ ; since $h_{\HH}$ is a refinement from $\HH\cup\QH$
to $\Base_{\RCCH}\cup\left\{ \vide\right\} $~\cite{renz1999maximal}
and $h_{\PA}$ is a refinement from $\PA$ to the set $\PAmax$).

$\S$ is algebraically stable by $H_{\S}$. Indeed, we have the following
three properties. First, $\HH$ and $\QH$ are algebraically stable
for the composition by $h_{\HH}$~\cite{renz1999maximal}. Second,
$\PA$ is algebraically stable for the composition by $h_{\PA}$.
Third, $\S$ is algebraically stable for the projection: for any $\conv$-consistent
relation $R\in\S$, $H_{\S}\left(R\right)$ is $\conv$-consistent
(by Lemma~\ref{lem:voisinage-stable-1} as this property is local,
it suffices to prove it for the pairs of combined algebras for it
to be true for the entire combination).

Algebraically consistent networks over $\left(\Base\cup\left\{ \left(\vide,\ldots,\vide\right)\right\} \right)^{l}\times\PAmax$
are satisfiable (by Lemma~\ref{lem:BxPA_traitable-1}.

Moreover, on the one hand, $\S$ is a subclass (since $\S$ is Cartesian
and each $\S_{i}$ is a subclass~\cite{renz1999maximal}). On the
other hand, $\S$ is $\conv$-closed (by Lemma~\ref{lem:voisinage-clos-1}
and since $\S$ is a Cartesian subclass). $\S$ is thus algebraically
tractable~(by the refinement theorem~\cite{cohen2017checking}). 
\end{proof}
Recall that with algebraically tractable subclasses, to decide satisfiability,
it suffices to compute the algebraic closure and check that no
component of a constraint is empty. A worklist implementation of
the closure takes $\mathcal{O}(mn^{3})$ time, where $n$ is the number
of variables and $m$ the number of components (the time slices and
the point-algebra component). Each component of a constraint can
lose only a constant number of atoms. A change requires at most
$\mathcal{O}(n)$ composition updates within its slice and one
projection update per outgoing nontrivial projection. There are
only $\mathcal{O}(m)$ such projections overall, between consecutive
time slices or between a time slice and the point-algebra component.
The composition and projection updates therefore take
$\mathcal{O}(mn^{3})$ and $\mathcal{O}(mn^{2})$ time, respectively.

\section{Conclusion}

First, we have make several contributions to the formal framework
of multi-algebras: we have identified properties to simplify the application
of the two tractability theorem, which we then used to prove the tractability
of particular spatio-temporal fragments

Second, we have focused on $\TRCCHsv$, the qualitative formalism
of topological temporal sequences describing the evolution of constant-size
regions at instants between which there are no intermediary relations
(i.e. at time points which characterize all the qualitative changes).
We have identified large algebraically tractable Cartesian subalgebras.
This contrasts with the context of variable-size regions where there
are no such subclasses.

It should be possible to identify other algebraically tractable subclasses
for $\TRCCHsv$. The tractability limit of the subalgebras should
be precisely determined. Note that the identification of universes
ensuring the completeness of $\TRCCHsv$ remains an open problem.

Concerning the applications, $\TRCCHsv$ can be used to decide if
it is possible to go from a topological scenario $S$ to another $S'$
by respecting the constraints of a chosen network $N$, with at most
$m$ qualitative changes and with constant-size regions. They also
can be used to determine one of the corresponding intermediate temporal
sequences. This problem should be useful for spatial planning. When
$S$, $S'$, and $N$ correspond to one of the previous algebraically
tractable subclasses (for instance when $S$, $S'$, and $N$ are
over $\HH$ or over $\QH$), the problem is polynomial. Otherwise,
it is possible that using tractable subclasses still speeds up the
resolution of the problem, as in the classic case~\cite{ligozat2013qualitative}.

\bibliographystyle{named}
\bibliography{biblio_fq}

\end{document}